\pdfoutput=1
\documentclass[11pt,a4paper,twocolumn]{article}
\usepackage[a4paper,left=25mm,right=25mm,top=25mm,bottom=25mm,columnsep=6mm]{geometry}
\usepackage[T1]{fontenc}
\usepackage[utf8]{inputenc}
\usepackage{times}
\usepackage{latexsym}
\usepackage{microtype}
\usepackage{amsmath,amssymb,graphicx,booktabs,tabularx,array,multirow}
\usepackage[table]{xcolor}
\usepackage{caption,enumitem,fancyvrb,etoolbox,titlesec}
\usepackage{placeins,stfloats}
\usepackage[colorlinks=true,linkcolor=aclblue,citecolor=aclblue,urlcolor=aclblue]{hyperref}

\definecolor{aclblue}{RGB}{0, 0, 128}
\definecolor{rowtint}{RGB}{244, 246, 250}
\definecolor{boxbg}{RGB}{248, 249, 251}
\definecolor{rulegray}{RGB}{180, 185, 195}

\titleformat{\section}{\large\bfseries\raggedright}{\thesection}{0.55em}{}
\titlespacing*{\section}{0pt}{8pt plus 1.5pt minus 1pt}{3pt plus 0.8pt minus 0.8pt}
\titleformat{\subsection}{\normalsize\bfseries\raggedright}{\thesubsection}{0.5em}{}
\titlespacing*{\subsection}{0pt}{6pt plus 1pt minus 0.8pt}{2pt plus 0.5pt minus 0.5pt}

\setlist{nosep,leftmargin=1.1em,itemsep=0.8pt,topsep=1.2pt}
\newcommand{\KL}{\operatorname{KL}}
\newcommand{\OPD}{\operatorname{OPD}}

\newcommand{\sens}{\textsc{SENS}}
\newcolumntype{Y}{>{\raggedright\arraybackslash}X}
\newcommand{\mypara}[1]{\vspace{2pt}\noindent\textbf{#1}\hspace{0.35em}}

\begin{document}
\raggedbottom

\twocolumn[{
\begin{center}
\vspace*{-3mm}
{\fontsize{14.5}{18}\selectfont\bfseries SENS: Self-Evolving LLM via OPD for Needs-Driven Synthesis}\\[5pt]
{\normalsize\bfseries Yanfei Zhang$^{1}$ \quad Xu Lin$^{2}$ \quad Gengsheng Li$^{3}$ \quad Guanting Dong$^{4}$ \quad Size Wu$^{5}$}\\
{\normalsize\bfseries Chengpeng Li$^{1}$ \quad Xiaohui Wu$^{6}$ \quad Shuwei Sun$^{1}$ \quad Jiayi Zhang$^{7*}$}\\[3pt]
{\footnotesize $^{1}$Independent Researcher \quad $^{2}$International Digital Economy Academy (IDEA)}\\
{\footnotesize $^{3}$Institute of Automation, Chinese Academy of Sciences \quad $^{4}$Renmin University of China}\\
{\footnotesize $^{5}$Shanghai Jiao Tong University \quad $^{6}$Jimei University \quad $^{7}$The Hong Kong University of Science and Technology (Guangzhou)}
\vspace{3.5mm}
\end{center}
}]

\renewcommand{\thefootnote}{\fnsymbol{footnote}}
\footnotetext[1]{Corresponding author.}
\renewcommand{\thefootnote}{\arabic{footnote}}

\begin{center}
{\normalsize\bfseries Abstract}
\end{center}
\vspace{-4pt}
{\footnotesize\noindent\hspace{0.15em}\begin{minipage}{0.97\columnwidth}
Sustained LLM self-evolution depends on continually generating training data suited to the model's current state rather than relying on static corpora or manually escalating surface complexity. We introduce \sens{} (\textbf{S}elf-\textbf{E}volution via \textbf{N}eeds-Driven \textbf{S}ynthesis), which uses a model's post-RL copy to expose capability gaps via token-level KL divergence, synthesizes targeted problems within a fixed pipeline, and iterates self-evolution via on-policy distillation (OPD) and reinforcement learning (RL). Starting from a base model forked into student and teacher copies, \sens{} performs one cold-start RL update on 1,024 external math problems and then operates entirely without external problem banks under a fixed finite-integer interpreter. Each round trains a synthesizer to amplify teacher--student conditional divergence, transfers preferences via OPD, re-selects RL problems by combining divergence with verifiable accuracy advantage, and runs GRPO from a student copy to form the next teacher. Over nine self-generated rounds on Qwen3-4B, \sens{} raises the six-benchmark math average by 24.28 percentage points above the cold-start teacher to 68.05\% (AIME2024: 28.96\% $\to$ 60.42\%), transferring across mathematical structures to geometry and continuous math (45.33\% of AIME net gain) and zero-shot to coding. Mechanistic analysis explains why this loop works: same-architecture teachers allow small-budget synthetic OPD to reliably absorb policy preferences, outcome-advantage re-selection isolates residual gaps even when average token distributions are close, and each RL round introduces new update directions rather than repeating prior extrapolation.
\end{minipage}}
\vspace{3pt}

\begin{figure*}[!t]
\centering\includegraphics[width=0.78\textwidth]{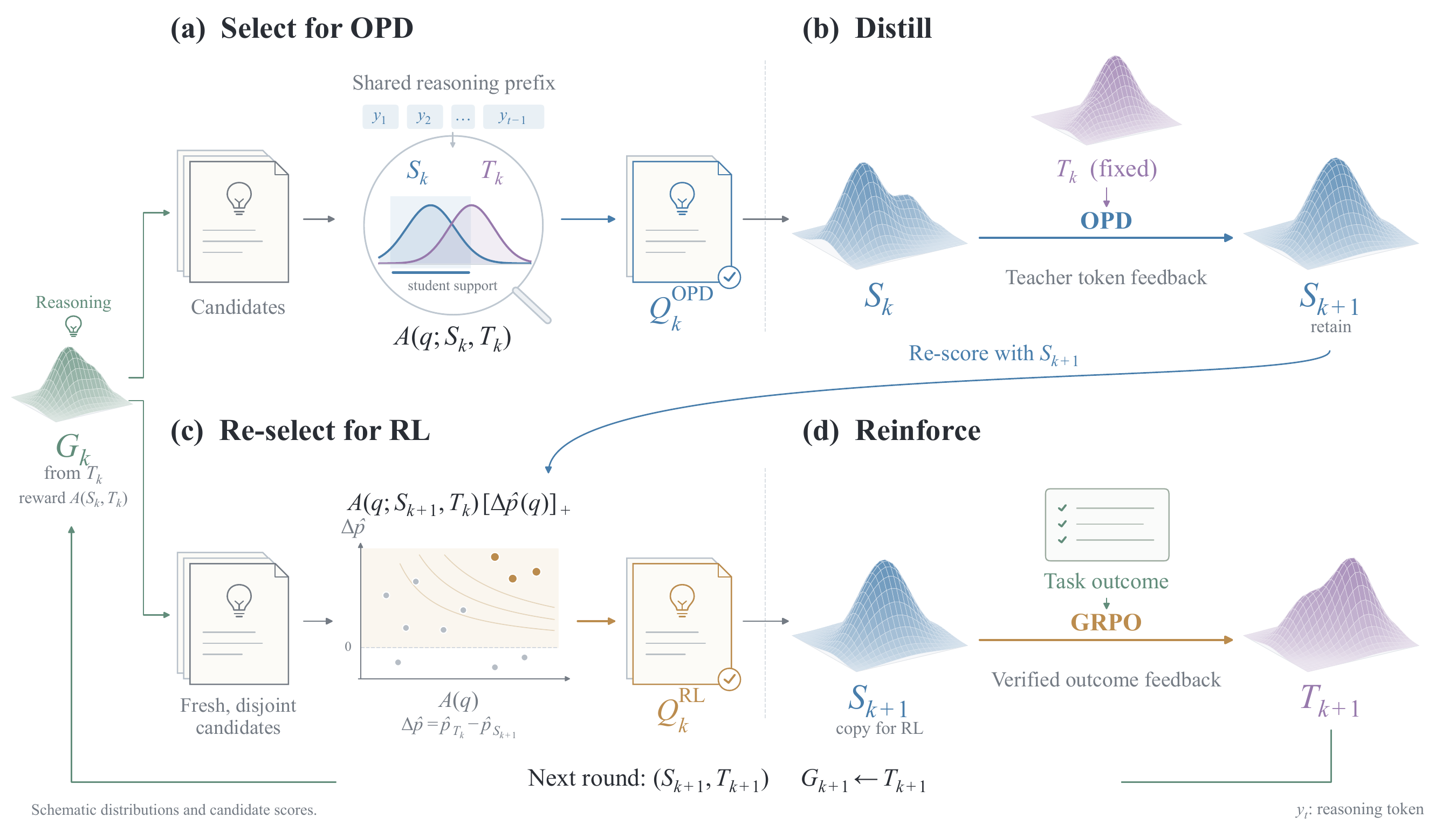}
\caption{Overview of the \sens{} loop. Each round initializes synthesizer $G_k$ from $T_k$ and optimizes it with teacher--student divergence. Pool $\mathcal{A}_k$ selects OPD problems ($S_k \to S_{k+1}$); disjoint pool $\mathcal{B}_k$ re-selects RL problems by divergence and accuracy advantage, and GRPO from a copy of $S_{k+1}$ yields $T_{k+1}$.}
\label{fig:method}
\end{figure*}

\section{Introduction}
In standard LLM post-training, data is treated as a static external resource. Yet a problem's learning value shifts across stages: models reaching the same final answer may assign different next-token distributions on shared prefixes, while overly difficult problems yield little learnable signal. Data utility depends on how the current policy distributes probability over the reasoning states a problem induces.

This matters directly for multi-round self-evolution. After initial post-training, a system must decide \textbf{what to learn next and where fresh supervision comes from}. Re-training on old data saturates, ungrounded self-generation risks collapse~\cite{collapse}, and rule-based complexity escalation confuses surface intricacy with learning value. We instead let policy differences emerging during training guide what data the next round synthesizes.

Verifiable RL~\cite{grpo,deepseekr1} and on-policy distillation (OPD)~\cite{gkd} are naturally complementary: RL usually creates a stronger copy of the model from outcome feedback, while OPD transfers its token-level preferences along student prefixes. Recent work shows self-generated prompts support distillation (DF-OPD~\cite{dfopd}) and divergence rewards guide prompt synthesis (A2D~\cite{a2d}). Building on this, \sens{} (Self-Evolution via Needs-Driven Synthesis) uses a model's post-RL copy to expose capability gaps via KL divergence, synthesizes suitable problems in a fixed pipeline, absorbs preferences via OPD, and runs verifiable RL again to produce the next copy---turning single-round distillation into repeatable self-evolution.

We test this loop inside a closed finite-integer constraint space backed by a fixed interpreter for syntax validation, exact enumeration, and rendering. Over nine self-generated rounds on Qwen3-4B, \sens{} raises the six-benchmark math average by +24.28 pp above the cold-start teacher (to 68.05\%) and transfers zero-shot to coding. Our contributions are:
\begin{itemize}
\item \textbf{A repeatable RL-copy + OPD self-evolution pipeline (\sens{}):} After one cold start, a fixed pipeline alternates KL-driven synthesis, OPD, outcome re-selection, and GRPO with no external problem banks.
\item \textbf{Substantial external-data-free gains and transfer:} Nine synthetic rounds drive 89.7\% of total math gain (+24.28 pp) and transfer to geometry, continuous math, and competitive coding.
\item \textbf{Mechanistic analysis across all 20 checkpoints:} Using math benchmarks, synthetic pools, and coding trajectories, we analyze OPD fitting, RL update directions, re-selection, and cross-structure transfer.
\end{itemize}

\section{Related Work}
\sens{} sits at the intersection of verifiable RL, reasoning data synthesis and online curricula, zero-data self-play, and on-policy distillation (Table~\ref{tab:related}).

\mypara{Verifiable RL and Reasoning Boundaries.}
GRPO~\cite{grpo}, DeepSeek-R1~\cite{deepseekr1}, Kimi k1.5~\cite{kimik15}, and Qwen3~\cite{qwen3} show that objective outcome verification elicits long-chain reasoning. DAPO~\cite{dapo}, Dr.~GRPO~\cite{drgrpo}, and SimpleRL-Zoo~\cite{simplerl} refine entropy and length stability, while comparative studies highlight online RL's stronger generalization and lower forgetting relative to SFT~\cite{sftvsrl,rlsrazor}. Addressing the debate on whether RL merely sharpens pass@1~\cite{rlboundary} or expands reachable coverage~\cite{prorl}, we embed RLVR in a nine-round self-generated loop and track both avg@16 and pass@16 in Section~\ref{sec:gain}.

\mypara{Reasoning Data Synthesis and Online Curricula.}
Offline synthesis has progressed from Self-Instruct~\cite{selfinstruct} to WizardMath~\cite{wizardmath}, MetaMath~\cite{metamath}, DART-Math~\cite{dartmath}, OpenMathInstruct-2~\cite{openmath2}, ScaleQuest~\cite{scalequest}, and PromptCoT~\cite{promptcot}, but remains decoupled from the evolving policy and often equates difficulty with value. Online curricula adapt via prioritized sampling~\cite{kimik15}, dynamic filtering~\cite{dapo}, moderate-difficulty targeting (ODF~\cite{odf}), or bandit scheduling (SEC~\cite{sec}), echoing two-policy regret in unsupervised environment design (PAIRED~\cite{paired}). \sens{} refines dual-policy disagreement to token-level conditional distributions for synthesis and pairs it with post-OPD outcome advantage for RL selection.

\mypara{Iterative Self-Improvement and Zero-Data Self-Play.}
STaR~\cite{star}, ReST/ReST$^{\rm EM}$~\cite{rest,restem}, SPIN~\cite{spin}, and Self-Rewarding LMs~\cite{selfreward} explore iterative bootstrapping, though ungrounded recursion risks collapse~\cite{collapse}. Recent zero-data self-play bifurcates into two verification paradigms: \emph{verifier-free consensus self-play}---such as R-Zero~\cite{rzero}, SQLM~\cite{sqlm}, and Self-Challenging Agents~\cite{selfchallenging}---which relies on majority-vote pseudo-labels or self-written tests but faces label noise over rounds; and \emph{deterministic-verifier self-play}---such as Absolute Zero (AZR)~\cite{azr} and SPIRAL~\cite{spiral}---which grounds rewards in code executors or game engines. \sens{} builds on deterministic verification for noise-free grounding, while going beyond scalar pass-rate feedback by coupling process-level distributional divergence with local outcome advantage.

\mypara{On-Policy Distillation and Divergence-Driven Selection.}
To mitigate SeqKD's exposure bias~\cite{seqkd}, MiniLLM~\cite{minillm}, GKD (OPD)~\cite{gkd}, and DistiLLM~\cite{distillm} match teacher distributions on student-sampled prefixes; recent work also analyzes teacher reachability in OPD from a statistical manifold view~\cite{jing2026manifold} (a lens we apply in Section~\ref{sec:analysis}). On the data side, DF-OPD~\cite{dfopd} and A2D~\cite{a2d} validate self-generated prompts and support-aware divergence rewards for single-round distillation, while DCE+SRCL~\cite{dce}, NPO/NPD~\cite{npo}, and OPSE~\cite{opse} construct self-distillation targets via privileged hints/answers or later checkpoints. In \sens{}, student and teacher receive identical problem statements; divergence arises purely from verifiable RL updates and is continually refreshed across rounds.

\begin{table*}[!t]
\centering\scriptsize
\caption{Comparison of \sens{} with related paradigms across feedback sources, data adaptation, and supervision evolution.}
\label{tab:related}
\begin{tabularx}{\textwidth}{>{\raggedright\arraybackslash}p{31mm}YYY}
\toprule
Paradigm & Feedback / Divergence Source & Data Adaptation to Current Policy & Next-Round Supervision Source\\\midrule
Online curricula~\cite{dapo,odf,sec,paired} & Scalar pass rate or dual-agent regret & Filter or reweight pool by accuracy band & Existing bank or parametric generator\\
Verifier-free self-play~\cite{rzero,sqlm,selfchallenging} & Majority-vote pseudo-labels or self-tests & Challenger targets moderate consensus & Internal consensus or self-written tests\\
Verified self-play~\cite{azr,spiral} & External executor or game engine & Generate solvable tasks near mid pass rate & Deterministic scalar outcome reward\\
Data-free / active OPD~\cite{dfopd,a2d,jing2026manifold} & Teacher divergence or 1-round extrapolation & Synthesize prompts for a given teacher & Fixed/single-round teacher \& student\\
Privileged-context SD~\cite{dce,opse} & Privileged answer/hint conditional gap & Co-generate prompts and hints & Model conditioned on privileged context\\
Temporal SD~\cite{npo} & Later-stage RL policy on same trajectory & Transfer later policy on task prompts & Later RL checkpoint along training\\
\rowcolor{rowtint}\textbf{\sens{} (Ours)} & \textbf{KL divergence from post-RL copy} & \textbf{Fixed-pipeline synthesis + outcome re-selection} & \textbf{New teacher via GRPO on student copy}\\
\bottomrule
\end{tabularx}
\end{table*}

\section{Method}
\mypara{Motivation.}
Sustaining self-improvement without external problem banks requires addressing two practical questions: (1) how to identify what the current model should learn next---relying solely on error rates or hand-crafted complexity rules often produces problems that are uninformative or beyond current reach; and (2) how to keep supervision reliable across rounds---ungrounded self-generation accumulates noise, while single-round RL saturates on static prompts. \sens{} starts from a simple premise: once verifiable RL produces a stronger copy of the model, conditional distribution differences (measured via token-level KL divergence) between the pre-RL and post-RL copies on shared reasoning prefixes directly reveal concrete, learnable capability gaps. Within a fixed synthesis-and-verification pipeline, we synthesize problems targeting this gap, absorb teacher preferences with OPD, and re-select problems with remaining accuracy advantage for a new RL round, turning single-round gains into repeatable self-evolution.

\mypara{Loop State and Cold Start.}
Let $S_k$ and $T_k$ denote the student and teacher at round $k$. Starting from a base model $S_1$, running one verifiable RL update on a small external seed set $D_0$ yields the initial teacher $T_1$. In every round, $S_k$ and $T_k$ share identical architecture and differ only by verifiable RL updates. Entering round $k$, we clone $T_k$ to initialize synthesizer $G_k$ (used solely for generation). A fixed deterministic interpreter maps each structured specification $z$ from $G_k$ to a natural-language question $q$ and exact ground truth $a$; verifier $V(q,y)\in\{0,1\}$ grades final answers only, and both student and teacher see only $q$ during solving (Figure~\ref{fig:method}).

\mypara{Prompt-Induced Policy Divergence.}
Given question $q$, the student samples trajectory $y\sim S(\cdot\mid q)$. At prefix $h_t=(q, y_{<t})$, let $A_t, B_t$ be the student and teacher top-$K$ token sets, $U_t=A_t\cup B_t$, and $\bar p$ the renormalized distribution on $U_t$. Following A2D~\cite{a2d}, we compute support-aware divergence:
\begin{align}
\delta_t &= \KL\!\left(\bar p_T^{U_t}\Vert \bar p_S^{U_t}\right),\qquad
\omega_t = \sum_{v\in A_t} p_T^t(v),\\
s_t &= \min\!\Big\{1,\frac{\delta_t}{\delta_{\rm ref}+\epsilon}\Big\}\omega_t,
\end{align}
where $\omega_t$ down-weights teacher mass outside the student's support and $\delta_{\rm ref}$ is a reference divergence scale calibrated on a prompt batch. The prompt score is:
\begin{equation}
A(q; S, T) = \frac{1 - \lambda \min\{L/L_{\max}, 1\}}{L^\alpha}\sum_{t\in \mathcal{I}(y)} s_t,
\label{eq:a2d}
\end{equation}
where $L=|\mathcal{I}(y)|$ and $\alpha, \lambda$ control length normalization and truncation damping.

\mypara{Synthesizer Optimization and OPD.}
With $(S_k, T_k)$ fixed, GRPO~\cite{grpo} optimizes $G_k$ using reward $A(q;S_k,T_k)$ minus an in-batch text similarity penalty (invalid tasks receive 0). $G_k$ then samples and validates a deduplicated candidate pool $\mathcal{A}_k$ of size $M$, selecting the top $N_{\rm OPD}$ problems by $A(q;S_k,T_k)$ as $Q_k^{\rm OPD}$. On $Q_k^{\rm OPD}$, the student samples online while frozen $T_k$ supplies top-$K$ token feedback $a_t(v)=\bar p_{\rm old}^{A_t}(v)[\log T_k(v\mid h_t)-\log\pi_{\rm old}(v\mid h_t)]$, producing updated student $S_{k+1}=\OPD(S_k, T_k, Q_k^{\rm OPD})$.

\mypara{Post-OPD Re-Selection and Teacher Update.}
After OPD, $G_k$ samples a fresh disjoint pool $\mathcal{B}_k$ of size $M$. We re-calibrate and compute $A(q;S_{k+1},T_k)$ on $S_{k+1}$ prefixes, draw $m$ rollouts per model to estimate accuracy $\widehat p_M(q)=\frac{1}{m}\sum_{i=1}^m V(q,y_i^M)$, and select the top $N_{\rm RL}$ problems $Q_k^{\rm RL}$ by:
\begin{equation}
w_k(q) = A(q; S_{k+1}, T_k)\cdot\big[\widehat p_{T_k}(q) - \widehat p_{S_{k+1}}(q)\big]_+.
\label{eq:selection}
\end{equation}
Multiplying by $[\widehat p_{T_k}(q)-\allowbreak\widehat p_{S_{k+1}}(q)]_+$ directs RL toward problems where the teacher still outperforms the distilled student. Finally, a separate copy of $S_{k+1}$ runs GRPO with binary verified rewards $r_i=V(q,y_i)$ to yield $T_{k+1}=\operatorname{GRPO}(S_{k+1}, Q_k^{\rm RL}, V)$, advancing the loop with $(S_{k+1},T_{k+1})$ and $G_{k+1}\leftarrow T_{k+1}$. No downstream benchmark scores are used for selection.

\section{Experiments}
\label{sec:experiments}
\begin{table*}[!t]
\centering\footnotesize
\setlength{\tabcolsep}{3pt}
\caption{Performance (\%) of base model ($S_1$), cold-start teacher ($T_1$), and round-9 teacher ($T_{10}$) on six math benchmarks (31,744-token cap; avg@16 for competitions, avg@4 for MATH500; deltas in percentage points).}
\label{tab:main}
\begin{tabular*}{\textwidth}{@{\extracolsep{\fill}}lrrrrrrr@{}}
\toprule Model / Stage & AIME24 & AIME25 & AIME26 & AMC23 & BRUMO25 & MATH500 & Avg.\\\midrule
$S_1$ &24.79&20.42&20.62&66.56&29.58&83.95&40.99\\
$T_1$ &28.96&23.96&20.00&71.25&31.25&87.20&43.77\\
$T_{10}$ &\textbf{60.42}&\textbf{54.17}&\textbf{49.79}&\textbf{94.06}&\textbf{55.83}&\textbf{94.00}&\textbf{68.05}\\\midrule
Cold start: $T_1-S_1$ &+4.17&+3.54&$-0.62$&+4.69&+1.67&+3.25&+2.78\\
\rowcolor{rowtint}Self-evolution: $T_{10}-T_1$ &\textbf{+31.46}&\textbf{+30.21}&\textbf{+29.79}&\textbf{+22.81}&\textbf{+24.58}&\textbf{+6.80}&\textbf{+24.28}\\
Total: $T_{10}-S_1$ &+35.63&+33.75&+29.17&+27.50&+26.25&+10.05&+27.06\\
\bottomrule
\end{tabular*}

\vspace{4pt}
\caption{Zero-shot transfer of the same math-only lineage to six coding benchmarks (pass@1, \%, 16,384-token total context; deltas from unrounded values). LiveCodeBench uses v5\_v6; MBPP+ uses lenient grading; APPS Interview uses the 1K split.}
\label{tab:transfer}
\begin{tabular*}{\textwidth}{@{\extracolsep{\fill}}lrrrrrrr@{}}
\toprule Model / Stage & LiveCodeBench & MBPP+ & APPS Intro. & APPS Interview & APPS Comp. & CodeContests & Avg.\\\midrule
$S_1$ & 20.91&68.00&46.90&19.30&8.50&8.48&28.68\\
$T_1$ & 22.15&\textbf{68.30}&47.30&20.70&8.30&6.67&28.90\\
$T_{10}$ & \textbf{24.93}&67.20&\textbf{51.30}&\textbf{23.40}&\textbf{9.60}&\textbf{10.91}&\textbf{31.22}\\
\midrule
Cold start: $T_1-S_1$ & +1.24&+0.30&+0.40&+1.40&$-0.20$&$-1.82$&+0.22\\
\rowcolor{rowtint}Self-evolution: $T_{10}-T_1$ &\textbf{+2.78}&$-1.10$&\textbf{+4.00}&\textbf{+2.70}&\textbf{+1.30}&\textbf{+4.24}&\textbf{+2.32}\\
Total: $T_{10}-S_1$ & +4.02&$-0.80$&+4.40&+4.10&+1.10&+2.42&+2.54\\
\bottomrule
\end{tabular*}
\end{table*}

\subsection{Experimental Setup}
\mypara{Models and Training.}
We start from Qwen3-4B~\cite{qwen3} ($S_1$, non-thinking mode). Cold start runs 64 full-parameter GRPO steps on 1,024 DAPO math problems~\cite{dapo} to yield $T_1$, followed by nine external-data-free \sens{} rounds ($S_2, T_2, \dots, S_{10}, T_{10}$). We set $K=16$, $\alpha=0.5$, $\lambda=0.3$, 95th-percentile $\delta_{\rm ref}$ on 200 prompts, 0.1 similarity penalty, $M=2{,}048$, $N_{\rm OPD}=N_{\rm RL}=256$, and $m=8$ rollouts, running 20 synthesizer steps and 32 steps each for OPD and RL per round (lr $10^{-6}$, 8$\times$A100 80GB; Appendix~\ref{sec:config}).

\mypara{Task Space and Deterministic Synthesis Logic.}
To eliminate pseudo-label noise without external corpora, synthesis operates in a closed finite-integer grammar with a fixed interpreter. Given a single minimal prompt (no hand-crafted curriculum across rounds; Appendix Fig.~\ref{box:prompt}), the synthesizer outputs a three-field JSON object $z$: (i)~\texttt{variables}: 1--3 integer variables $x,y,z$ with bounds in $[-100,100]$ and Cartesian space $|\mathcal{X}(z)|\le 20{,}000$; (ii)~\texttt{constraints}: 1--6 arithmetic comparisons using only \texttt{+ - * \% //}, integer powers \texttt{**0}--\texttt{**4}, six comparators, and optional \texttt{and/or}, defined everywhere with no external functions or libraries; (iii)~\texttt{query}: \texttt{count}, \texttt{sum}, \texttt{min}, or \texttt{max} over feasible solutions. \textbf{This grammar is strictly confined to finite-integer arithmetic and contains no geometry, continuous functions, trigonometry, logarithms, complex numbers, or infinite series.}

The fixed interpreter deterministically executes three steps: (1)~\textbf{validity verification}, checking syntax, space bounds, and non-empty feasible set $\mathcal{F}(z)=\{x\in\mathcal{X}(z):C_z(x)=1\}$ (invalid specs get 0); (2)~\textbf{exact enumeration}, exhaustively evaluating $\mathcal{X}(z)$ to obtain noise-free answer $a$ independent of teacher ability; and (3)~\textbf{rendering and isolation}, translating $z$ into natural-language question $q$ so solving/OPD see only $q$ and RL uses binary answer matching. Across nine rounds, 36,864 candidates are verified, selecting 2,304 OPD and 2,304 RL tasks.

\mypara{Evaluation and Probing Protocol.}
All math checkpoints are evaluated with a 31,744-token cap ($\text{temp}=0.7, \text{top-}p=0.95$) across six benchmarks: AIME24/25/26 (30 each), AMC23 (40), BRUMO25 (30) at 16 samples/problem, and MATH500 (500~\cite{mathdata,prm800k}) at 4 samples/problem, reporting avg@$n$ and macro average. Distributional probes follow~\cite{jing2026manifold}, computing exact full-vocabulary \texttt{float32} top-16 overlap and reverse KL across all 20 checkpoints on AIME (90 problems, both $S_1$ and $T_{10}$ prefixes), rounds 1/5/9 on-policy pools A/B, and 100 CodeContests problems. Zero-shot code transfer covers LiveCodeBench~\cite{livecodebench}, MBPP+~\cite{evalplus}, APPS~\cite{apps}, and CodeContests~\cite{codecontests} (16,384-token context; Appendix~\ref{sec:config}).

\subsection{Main Results}
\mypara{Mathematical Reasoning.}
Table~\ref{tab:main} shows that 1,024-problem cold start adds +2.78 pp (40.99\% $\to$ 43.77\%), whereas the nine external-data-free \sens{} rounds add a further \textbf{+24.28 pp} to 68.05\% (89.7\% of total gain). AIME24/25/26 improve by +31.46, +30.21, and +29.79 pp; AMC23 and BRUMO25 gain +22.81 and +24.58 pp; MATH500 rises from 87.20\% to 94.00\%, climbing nearly monotonically across rounds ($T_2$ 50.69\% $\to$ $T_5$ 59.47\% $\to$ $T_8$ 64.78\% $\to$ $T_{10}$ 68.05\%).

\mypara{Zero-Shot Transfer to Coding.}
Without seeing any code data (Table~\ref{tab:transfer}), the six-benchmark coding average increases from 28.90\% ($T_1$) to 31.22\% ($T_{10}$, +2.32 pp vs.\ +0.22 pp from cold start). Gains concentrate on algorithmic competition benchmarks---CodeContests (+4.24 pp), APPS Introductory (+4.00 pp), LiveCodeBench (+2.78 pp), and APPS Interview/Competition---with only minor variance on short-snippet MBPP+ ($-1.10$ pp); Section~\ref{sec:transfer_analysis} examines the underlying cross-domain distribution shifts.

\section{Discussion and Mechanistic Analysis}
\label{sec:analysis}
To understand why \sens{} continues improving across nine external-data-free rounds, we analyze all 20 checkpoints ($S_1\text{--}S_{10}, T_1\text{--}T_{10}$) using the statistical manifold evaluation protocol of~\cite{jing2026manifold}, covering four questions: per-round OPD fitting and cumulative shift, e-geodesic directionality and re-selection, capability boundary changes, and cross-structure/cross-domain transfer (full tables in Appendix~\ref{sec:supp_tables}).

\subsection{Per-Round OPD Fitting and Cumulative Shift}
\label{sec:manifold}
\mypara{Motivation.}
Benchmark accuracy alone does not tell us whether a small per-round budget (256 synthetic problems and 32 OPD steps) actually fits each round's teacher, nor whether nine rounds accumulate genuine displacement rather than oscillating locally. We therefore measure full-vocabulary distributional fit and displacement across all 20 checkpoints.

\textbf{Finding: Across all nine rounds, 256 synthetic problems and 32 OPD steps consistently match same-architecture teacher reachability while accumulating a cumulative shift nearly 4$\times$ larger than cold start.}

\begin{figure*}[!t]
\centering\includegraphics[width=0.77\textwidth]{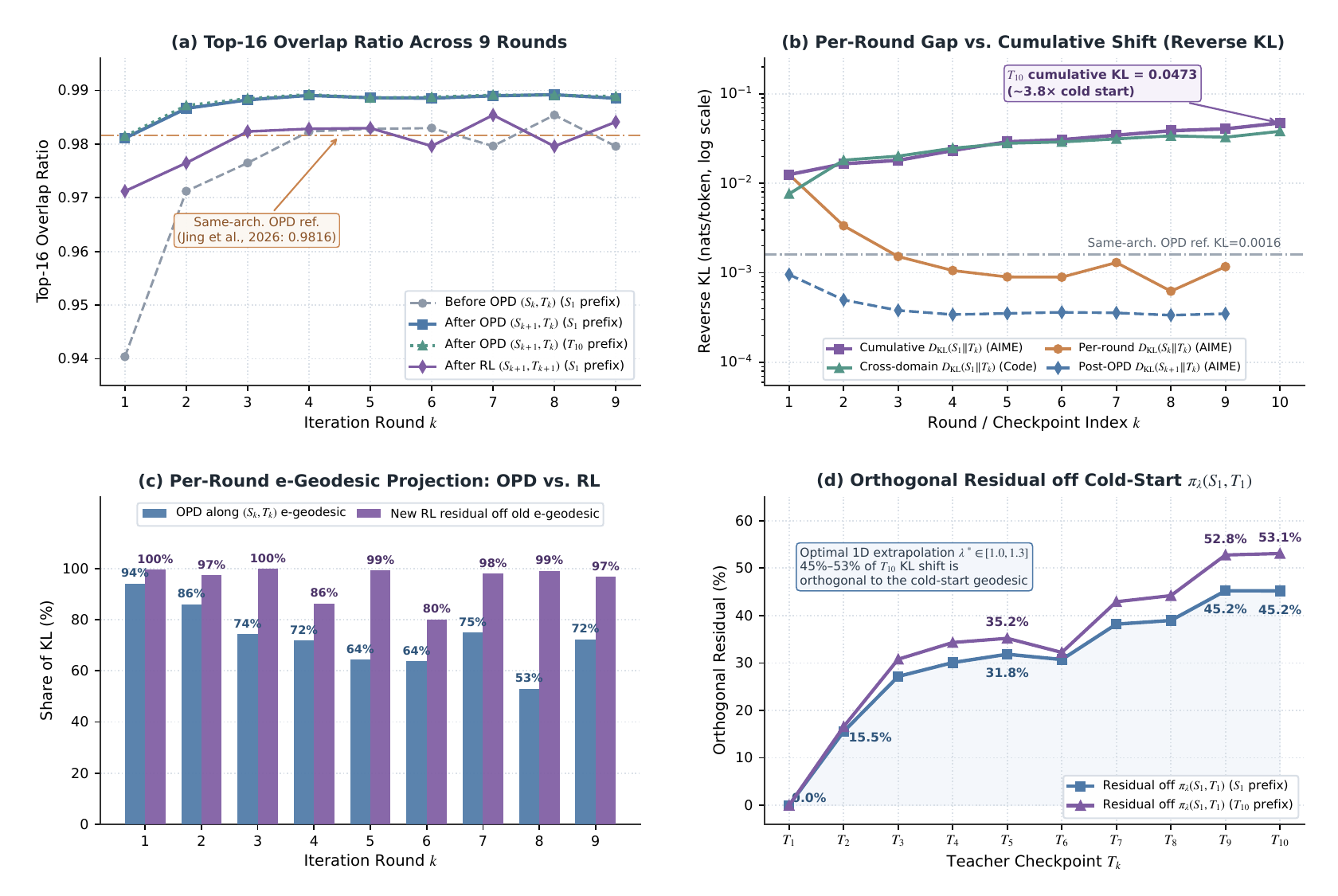}
\caption{Distributional fit and e-geodesic analysis across all 20 \sens{} checkpoints (metrics per~\cite{jing2026manifold}). \textbf{(a)} AIME top-16 overlap ($S_1$ and $T_{10}$ prefixes); post-OPD overlap matches or exceeds the same-architecture reference (0.9816). \textbf{(b)} Per-round gap $D_{\rm KL}(S_k\Vert T_k)$ stays near $10^{-3}$ while cumulative shift $D_{\rm KL}(S_1\Vert T_k)$ rises monotonically on AIME and CodeContests. \textbf{(c)} Per-round e-geodesic projection: OPD tracks $(S_k,T_k)$ (53\%--94\%) while new RL has 80\%--100\% residual off the old geodesic. \textbf{(d)} Orthogonal residual off cold-start $\pi_\lambda(S_1,T_1)$ reaches 45.2\% ($S_1$) and 53.1\% ($T_{10}$).}
\label{fig:manifold}
\end{figure*}

Viewing a fixed-architecture student's representable policies as a statistical manifold $\mathcal{M}=\{\pi_\theta:\theta\in\Theta\}$, reverse-KL OPD projects the teacher onto $\mathcal{M}$~\cite{jing2026manifold}. Prior work finds that larger cross-size teachers often lie off $\mathcal{M}$ (top-16 overlap plateaus near $\sim 0.75$, KL 0.17--0.29), whereas same-architecture RL teachers lie on $\mathcal{M}$ by construction (reaching overlap 0.9816 and KL 0.0016 after 362 OPD steps on 17,398 external math prompts~\cite{jing2026manifold}), though single-round gains are bounded by that teacher.

Figure~\ref{fig:manifold}a--b and Table~\ref{tab:manifold_compact}a report all nine rounds of \sens{} on AIME (90 problems, both $S_1$ and $T_{10}$ prefixes). With \textbf{256 A2D-synthesized problems and 32 OPD steps} per round, post-OPD top-16 overlap reliably reaches \textbf{0.9811--0.9892} ($T_{10}$ prefix: 0.9815--0.9893) and reverse KL drops to \textbf{0.00034--0.00096} ($T_{10}$ prefix: 0.00040--0.00100) with no degradation across rounds; each subsequent RL stage re-opens reverse KL by 1.75--3.59$\times$ ($T_{10}$: 1.60--3.56$\times$). On student on-policy Pool A trajectories (Table~\ref{tab:manifold_compact}b), A2D selection amplifies pre-OPD reverse KL by \textbf{+48.9\% / +19.5\% / +12.9\%} over unselected prompts in rounds 1/5/9, and the 4,608 selected problems contain 98.7\% unique constant-stripped skeletons (2,271 OPD and 2,278 RL skeletons; Appendix Tables~\ref{tab:structure}--\ref{tab:examples}), enabling 32 OPD steps to remove 73.9\%--94.4\% of pool reverse KL.

Although per-round gaps $K_k=\allowbreak\KL(S_k\Vert T_k)$ remain small in rounds 2--9 (0.00062--0.00336, favoring stable OPD fitting~\cite{jing2026manifold}), nine rounds accumulate substantial total displacement (Figure~\ref{fig:manifold}b): from $S_1$ to $T_{10}$, top-16 overlap decreases monotonically from 0.9404 to \textbf{0.9008} and reverse KL grows to \textbf{0.04725} ($\sim$3.77$\times$ cold start and 40--75$\times$ late-round chords; forward KL 0.06081). The ratio of direct to cumulative symmetric-KL arc length along $S_1\to\dots\to S_{10}\to T_{10}$ is \textbf{0.559} ($T_{10}$ prefix: 0.476, well above a 10-step random walk's 0.316), indicating persistent directional progress rather than local oscillation.

\subsection{e-Geodesic Directions and Outcome Re-Selection}
\label{sec:geodesic}
\mypara{Motivation.}
Even with substantial cumulative shift, two questions determine why every stage of \sens{} is needed: (1) does multi-round RL add genuinely new directions rather than merely amplifying the cold-start update---and if so, why does RL turn away from prior directions without degenerating into high-dimensional drift? and (2) since post-OPD average token KL is very small, where does late-round RL signal come from, and why is outcome-advantage re-selection necessary?

\textbf{Finding: OPD moves along each round's 1D $(S_k,T_k)$ e-geodesic, whereas each RL round addresses new residual failure modes off that line while remaining positively aligned with the cumulative trajectory; outcome-advantage re-selection anchors these updates when average token KL is flat.}

\begin{table*}[!t]
\centering\scriptsize
\setlength{\tabcolsep}{1.2pt}
\caption{Distributional fit, e-geodesic projections, and on-policy Pool A/B diagnostics on representative rounds (full tables in Appendix Tables~\ref{tab:manifold_full}--\ref{tab:rl_online}).}
\label{tab:manifold_compact}
\begin{tabular*}{\textwidth}{@{\extracolsep{\fill}}crrrrrrr@{}}
\toprule
\multicolumn{8}{l}{\textit{(a) AIME 90 problems ($S_1$ prefix; $T_{10}$ prefix in parentheses): distributional fit, per-round e-geodesic, and cold-start residual}}\\
$k$ & Ov16 (Pre/Post) & RKL (Pre/Post) & Post-RL RKL & OPD Geo. ($\lambda^*$) & RL Resid. & $S_1\!\to\!T_{k+1}$ & Cold Resid.\\\midrule
1 & 0.9404 / \textbf{0.9811} & 0.01254 / \textbf{0.00096} & 0.00336 (3.51$\times$) & \textbf{94.2\%} (0.9) & \textbf{99.7\%} (100.0\%) & 0.01656 & 15.5\% (16.6\%)\\
5 & 0.9829 / \textbf{0.9886} & 0.00090 / \textbf{0.00035} & 0.00090 (2.54$\times$) & \textbf{64.3\%} (0.8) & \textbf{99.3\%} (99.2\%) & 0.03076 & 30.7\% (32.2\%)\\
\rowcolor{rowtint}9 & 0.9796 / \textbf{0.9885} & 0.00117 / \textbf{0.00035} & 0.00085 (2.44$\times$) & \textbf{72.3\%} (0.9) & \textbf{96.7\%} (96.7\%) & \textbf{0.04725} & \textbf{45.2\% (53.1\%)}\\\midrule
\multicolumn{8}{l}{\textit{(b) On-policy synthetic Pool A/B diagnostics (Rounds 1 / 5 / 9) and Round-9 Pool B accuracy \& online RL gain}}\\
\multicolumn{2}{l}{Pool subset \& stage} & $n$ & Ov16 (R1/R5/R9) & RKL (R1/R5/R9) & \multicolumn{3}{r}{Key comparison \& Round-9 accuracy (\% / pp)}\\\midrule
\multicolumn{2}{l}{Pool A sel., pre-OPD} & 128 & 0.934/0.977/0.972 & \textbf{0.0143/0.0018/0.0029} & \multicolumn{3}{r}{+48.9\% / +19.5\% / +12.9\% vs.\ unselected}\\
\multicolumn{2}{l}{Pool A sel., post-OPD} & 128 & \textbf{0.980/0.988/0.988} & \textbf{0.0008/0.0005/0.0005} & \multicolumn{3}{r}{32 OPD steps cut RKL 94.4\% / 73.9\% / 83.7\%}\\
\multicolumn{2}{l}{Pool B rand., pre-RL} & 256 & 0.981/0.988/0.988 & 0.0008/0.0004/\textbf{0.0004} & \multicolumn{3}{r}{R9 global acc.\ flat: 87.29 vs.\ 87.22 ($-0.07$ pp)}\\
\rowcolor{rowtint}\multicolumn{2}{l}{\textbf{Pool B RL (pre$\to$post)}} & \textbf{256} & \textbf{0.981/0.988/0.988} & \textbf{0.0004$\to$0.0020 (R9)} & \multicolumn{3}{r}{\textbf{RKL 1.00$\times$; +23.63 pp gap; online +9.52 pp}}\\
\bottomrule
\end{tabular*}
\end{table*}

\mypara{e-Geodesic Projections and Why RL Turns into New Directions.}
Along $(S_k, T_k)$, define the normalized geometric mixture (e-geodesic) $\pi_\lambda(v)=\operatorname{softmax}((1-\lambda)\log p_{S_k}(v)+\lambda\log p_{T_k}(v))$; prior work shows mild single-round extrapolation ($\lambda=1.2$) yields $\sim$1--2 pp gains~\cite{jing2026manifold}. Projecting $S_{k+1}$ and $T_{k+1}$ onto $\pi_\lambda(S_k,T_k)$ via exact full-vocabulary KL reveals a clear split (Figure~\ref{fig:manifold}c, Table~\ref{tab:manifold_compact}a):
\begin{itemize}
\item \textbf{OPD tracks the round geodesic:} Across all nine rounds, $S_{k+1}$ minimizes KL to $\pi_\lambda(S_k,T_k)$ at $\lambda^*\in[0.7,0.9]$, explaining \textbf{53.1\%--94.2\%} ($T_{10}$ prefix: 48.8\%--93.2\%) of $\KL(S_{k+1}\Vert S_k)$, with update cosines of 0.745--0.960---far above global temperature scaling (7.19\%--53.52\%, Appendix Table~\ref{tab:kl}).
\item \textbf{RL departs from the prior 1D line yet aligns globally:} $T_{k+1}$'s minimum KL residual off $\pi_\lambda(S_k,T_k)$ accounts for \textbf{80.1\%--100.0\%} of $\KL(T_{k+1}\Vert T_k)$ (7/9 rounds $\ge 96.7\%$; $T_{10}$ prefix: 74.4\%--100.0\%). Relative to the cold-start geodesic $\pi_\lambda(S_1,T_1)$ (Figure~\ref{fig:manifold}d), 1D extrapolation saturates at $\lambda^*\in[1.0,1.3]$ (matching~\cite{jing2026manifold}'s $\lambda=1.2$), while the orthogonal residual grows from 0\% ($T_1$) to \textbf{45.2\%} ($S_1$ prefix) and \textbf{53.1\%} ($T_{10}$ prefix) at $T_{10}$.
\end{itemize}

Three loop properties explain why RL consistently turns into new directions rather than retracing $(S_k\!\to\!T_k)$. First, RL starts from the distilled student $S_{k+1}$ (with reference KL anchored at $S_{k+1}$), where OPD has already absorbed most of the global shift along $(S_k,T_k)$ (46.1\%--92.4\% AIME RKL reduction; 73.9\%--94.4\% on Pool A). Second, unlike OPD---whose token gradient aligns with the 1D tangent $\log T_k - \log S_k$---GRPO uses only binary outcome rewards on a fresh deduplicated set $Q_k^{\rm RL}$ (98.7\% unique skeletons) and reinforces $S_{k+1}$'s own correct rollouts rather than matching $T_k$'s logits, pushing updates toward residual failure modes off the prior line (consistent with negative OPD--RL cosines in rounds 5 and 9, Appendix Table~\ref{tab:directions}). Third, pairwise step angles in symmetric-KL geometry rule out aimless high-dimensional drift: consecutive updates $(S_k\!\to\!T_k)$ and $(T_k\!\to\!T_{k+1})$ are nearly orthogonal locally (mean cosine 0.00 on $S_1$, $-0.07$ on $T_{10}$), yet each new step stays positively aligned with the cumulative shift $(S_1\!\to\!T_k)$ (mean +0.29, positive in 8/9 rounds, up to +0.55--+0.61; $T_{10}$ mean +0.18, up to +0.50), matching the 0.559 path efficiency and indicating block-wise progress across distinct reasoning weaknesses.

\mypara{Mean-KL Blind Spot and Outcome Re-Selection.}
Table~\ref{tab:manifold_compact}b shows how outcome re-selection anchors these new RL directions on Round-9 Pool B (2,048 tasks): on $S_{10}$'s on-policy rollouts, a random Pool B subset and the 256 re-selected RL problems $Q_9^{\rm RL}$ are \textbf{indistinguishable under token-averaged metrics} (top-16 overlap 0.9879 vs.\ 0.9877, reverse KL 0.00040 vs.\ 0.00040, ratio \textbf{1.00$\times$}; rounds 1 and 5 give 0.96$\times$ and 0.99$\times$). Yet while full-pool accuracy is flat (87.29\% vs.\ 87.22\%, $-0.07$ pp), teacher accuracy on the 256 re-selected tasks leads by \textbf{+23.63 pp} (84.62\% vs.\ 60.99\%, 253/256 mixed-reward groups). On 4,000+ token chains, sparse branching tokens determine correctness and get diluted by per-token averaging. Multiplying by $[\widehat p_{T_k}-\widehat p_{S_{k+1}}]_+$ in Eq.~\eqref{eq:selection} isolates these residual gaps so GRPO optimizes genuine weaknesses rather than drifting on saturated tasks, re-opening a 4.95--10.6$\times$ on-policy Pool B shift, lifting 4-pass online accuracy by \textbf{+9.52 pp} (74.37\% $\to$ 83.89\%; 8/8-solved groups 26.95\% $\to$ 43.36\%, Appendix Fig.~\ref{fig:selection} and Table~\ref{tab:rl_online}), and realizing Round-9's +5.83 pp AIME gain (Appendix Table~\ref{tab:phase}).

\subsection{Capability Boundary: Stabilization vs.\ Coverage}
\label{sec:gain}
\mypara{Motivation.}
Higher average accuracy (avg@$n$) can reflect either sharpening of already-solvable problems or expansion to newly solved ones. To separate both effects and inform the RL boundary debate~\cite{rlboundary,prorl}, we examine unbiased pass@$k$, majority-vote vote@$k$, and per-problem transitions on AIME.

\textbf{Finding: Nine-round gains stem from both stabilization of previously covered problems (65.8\%) and newly solved coverage (34.2\%), lifting both reliability and upper reach.}

\begin{figure}[!t]
\centering\includegraphics[width=0.84\columnwidth]{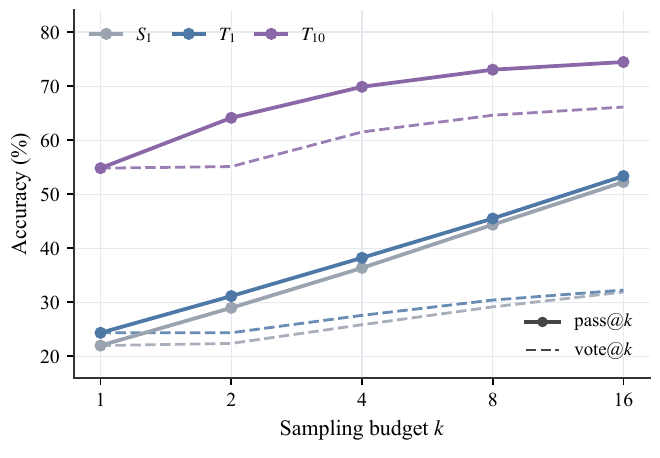}
\caption{Pass@$k$ (solid) and vote@$k$ (dashed) on 90 AIME24--26 problems. $T_{10}$ raises both coverage and voting stability at every budget.}
\label{fig:sampling}
\end{figure}

\begin{figure*}[!t]
\centering\includegraphics[width=0.72\textwidth]{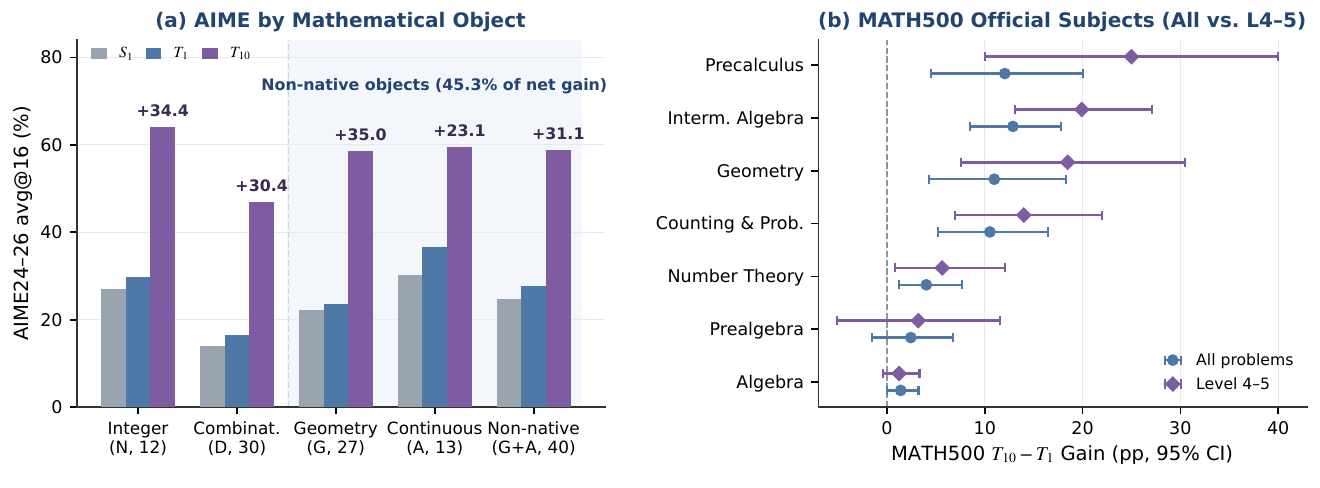}
\caption{Cross-structure transfer from finite-integer synthesis to non-native math objects. \textbf{(a)} AIME24--26 avg@16 (\%) by blind-annotated class; the 40 non-native geometry (G) and continuous-math (A) problems contribute 45.3\% of net gain. \textbf{(b)} MATH500 official subject gains $T_{10}-T_1$ (avg@4, pp, 95\% bootstrap CI) for all vs.\ Level 4--5 (Appendix Table~\ref{tab:structural_transfer}).}
\label{fig:structural_transfer}
\end{figure*}

Across 90 AIME problems at 16 samples/problem (Figure~\ref{fig:sampling}, Appendix Table~\ref{tab:sampling}), $T_1\to T_{10}$ raises avg@16 by +30.49 pp (95\% CI $[24.24, 36.88]$), pass@16 by +21.11 pp ($[13.33, 30.00]$, reaching 76.67\%, 70.00\%, and 76.67\% across the three years), and vote@16 by +33.89 pp ($[24.44, 43.35]$). Per-problem outcomes show 60 improved, 30 tied, and 0 regressed; problems solved at least once rise from 48 to 67 (19 newly solved from 0/16), and reliably solved problems ($\ge 12/16$) grow from 15 to 39. Of the 439 net additional correct samples (out of 1,440), 65.8\% (289) come from stabilizing previously covered items and 34.2\% (150) from newly solved items, with late rounds naturally shifting toward consolidation ($T_8\to T_{10}$ avg@16: 50.00\% $\to$ 54.79\%, reliable items: 33 $\to$ 39, pass@16: 80.00\% $\to$ 74.44\%).

\subsection{Cross-Structure and Cross-Domain Transfer}
\label{sec:transfer_analysis}
\mypara{Motivation.}
Because \sens{} synthesizes strictly within finite-integer arithmetic, a natural question is whether gains reflect narrow template practice rather than broader reasoning improvements. We therefore test transfer to mathematical objects absent from the grammar and inspect coding trajectories.

\textbf{Finding: Gains extend well beyond integer templates: non-native geometry and continuous math contribute 45.33\% of AIME net gain, MATH500 hard subsets show consistent gains, and pure-math rounds induce synchronized shifts on code prefixes.}

Using all 13,680 saved gradings of $S_1, T_1, T_{10}$ across the 660 math benchmark problems (10,000 stratified paired bootstrap resamples), we evaluate transfer under two protocols: (1)~blind-annotating all 160 competition problems (without viewing scores) into integer constraints (N), combinatorics/discrete (D), geometry (G), continuous/functions/trig/logs/complex (A), mixed geometry-discrete (M), and basic word problems (B), strictly defining G+A as the non-native core; and (2)~using official MATH500 \texttt{subject} and \texttt{level} labels~\cite{mathdata,prm800k}.

As shown in Figure~\ref{fig:structural_transfer} and Appendix Table~\ref{tab:structural_transfer}, on AIME24--26 (90 problems), the non-native core G+A (40 problems, 44.4\%) rises from 27.81\% ($T_1$) to 58.91\% ($T_{10}$, \textbf{+31.09 pp}, $[+21.56,+40.63]$ vs.\ +2.97 pp cold start), with 26 improved, 14 tied, 0 regressed, coverage expanding 24 $\to$ 31, and contributing 199 of 439 net correct answers (\textbf{45.33\%})---on par with the remaining 50 items (+30.00 pp). Pure geometry G (27 items) gains \textbf{+34.95 pp} (23.61\% $\to$ 58.56\%, $[+22.69,+47.22]$). Across all 160 competition problems, the 71 non-native items gain +25.26 pp (40.83\% of net gain), matching the remaining 89 items in relative error reduction (43.62\% vs.\ 43.97\%) and leading slightly in the hardest $T_1\in[0\%,25\%)$ tier (+34.46 pp vs.\ +30.32 pp). On MATH500 Level 4--5, Geometry (23 items) gains \textbf{+18.48 pp}, Precalculus (25 items) gains \textbf{+25.00 pp} (66.00\% $\to$ 91.00\%), and Intermediate Algebra (59 items) gains +19.92 pp. Concrete non-native examples move from 0/16 to stable solving (e.g., tetrahedron inradius 0/16 $\to$ 9/16, circumcircle tangent/chord 0/16 $\to$ 10/16, hyperbola rhombus and nested sine tangency both 0/16 $\to$ 11/16), with zero exact normalized text overlap between all 36,864 synthetic candidates and 660 test problems. Thus, verifiable finite-integer training strengthens broadly transferable habits such as algebraic simplification, constraint organization, and long-chain checking.

\mypara{Synchronized Distribution Shifts on Code Prefixes.}
Following~\cite{jing2026manifold}, we probe all 20 math-only checkpoints on 100 CodeContests problems ($S_1$ and $T_{10}$ prefixes; Figure~\ref{fig:manifold}b, Appendix Table~\ref{tab:manifold_full}). Without code training data, code prefixes mirror the math OPD-contraction / RL-expansion rhythm: in rounds 2--9, math OPD raises code top-16 overlap to \textbf{0.9824--0.9852} (cutting RKL by 21.9\%--71.5\%), and math RL re-expands RKL by 1.21--2.43$\times$. End-to-end $S_1\to T_{10}$ shift on code reaches RKL \textbf{0.03816} ($T_{10}$ prefix: 0.04079; overlap 0.8839/0.8703), comparable to AIME (0.04725) and aligned with zero-shot coding gains (+4.24 pp CodeContests, +2.32 pp overall).

\section{Discussion}
\label{sec:explanation}
Taken together, \sens{}'s external-data-free improvement pairs deterministic verification with three interacting elements inside a fixed pipeline (noting that by round 9, full Pool B accuracy is already flat at 87.29\% vs.\ 87.22\%, so the verifier alone does not prevent saturation):

\mypara{1. Exposing Capability Gaps via the Post-RL Copy.}
Verifiable RL creates policy differences between $S_k$ and $T_k$, while the student's prefix distribution $d_{S_k}(h\mid q)$ determines where they surface. Optimizing $G_k$ with A2D finds finite-integer prompts that amplify KL divergence, enabling 256 problems and 32 OPD steps per round to match same-architecture teachers (overlap 0.981--0.989) and accumulate multi-round displacement.

\mypara{2. Pairing OPD Priors with Outcome Re-Selection.}
OPD transfers dense token-level preferences without outcome labels, reshaping the starting point for RL (e.g., round-9 OPD adds +0.28 pp immediate AIME gain yet enables +5.83 pp from RL). Because post-OPD mean KL drops to $\sim 4\times 10^{-4}$ and dilutes sparse branching errors on long chains, Eq.~\eqref{eq:selection}'s advantage $[\widehat p_{T_k}-\widehat p_{S_{k+1}}]_+$ isolates mixed-reward tasks (253/256) so GRPO keeps moving into new directions off prior geodesics.

\mypara{3. Dual-Branch Reference Maintenance.}
Writing OPD as $F$, RL as $H$, and synthesis/re-selection as $\Psi$, \sens{} maintains two explicit branches:
\begin{equation}
\begin{split}
S_{k+1} &= F(S_k,T_k,Q_k^{\rm OPD}),\\
Q_k^{\rm RL} &= \Psi(G_k,S_{k+1},T_k,V),\\
T_{k+1} &= H(S_{k+1},Q_k^{\rm RL},V).
\end{split}
\end{equation}
$S_{k+1}$ consolidates prior teacher preferences while $T_{k+1}$ adds a verified RL step; their divergence becomes the target for $G_{k+1}$, sustaining multi-round evolution within a fixed pipeline.

\section*{Limitations}
\label{sec:limitations}
\mypara{Scale and Fine-Grained Ablation Scope.}
Due to the compute cost of multi-round training and long-context evaluation, our nine-round study uses one base model (Qwen3-4B) without larger scales, other model families, multi-seed variance, or matched-budget ablations isolating each sub-component (diagnostics in Appendix Table~\ref{tab:directions}). Isolating component effects across scales remains future work.

\mypara{Extensibility of Automatic Verification.}
Our pipeline relies on a finite-integer interpreter for noise-free feedback, suiting tasks with explicit rules or automatic grading; external-data-free evolution also remains grounded in the base model's pretrained priors. Extending \sens{} to open-ended proofs, software engineering, or scientific reasoning will require low-noise, scalable automatic verifiers and finer-grained semantic deduplication beyond exact text matching.

\section*{Acknowledgments}
We thank Lixin Liu (The Chinese University of Hong Kong) for participating in multiple discussions and providing timely guidance throughout this work.

\clearpage
\appendix
\section{Training Configuration and Prompt Interface}
\label{sec:config}
\begin{table*}[!tbp]
\centering\footnotesize
\caption{Training budget and hyperparameter configuration (8$\times$A100 80GB, full-parameter updates). Pools A and B each retain 2,048 valid deduplicated problems per round.}
\label{tab:training}
\begin{tabular*}{\textwidth}{@{\extracolsep{\fill}}lrrrr@{}}
\toprule
Hyperparameter & Cold-Start RL & Per-Round Synth. & Per-Round OPD & Per-Round Solver RL\\\midrule
Update steps / training problems & 64 / 1,024 & 20 / online & 32 / 256 & 32 / 256\\
Prompts per step / rollouts per prompt & 32 / 8 & 4 / 4 & 16 / 4 & 32 / 8\\
Learning rate / sampling temp. & $10^{-6}$ / 0.8 & $10^{-6}$ / 1.0 & $10^{-6}$ / 1.0 & $10^{-6}$ / 0.8\\
Ref.\ KL coeff. / entropy coeff. & 0.001 / 0 & 0.005 / 0.01 & none / 0 & 0.001 / 0\\
\bottomrule
\end{tabular*}
\end{table*}

\begin{figure*}[!tbp]
\centering
\setlength{\fboxsep}{7pt}
\setlength{\fboxrule}{0.6pt}
\fcolorbox{rulegray}{boxbg}{\begin{minipage}{.95\textwidth}
\footnotesize\ttfamily\raggedright
Generate one challenging finite-integer mathematics problem as a JSON definition.\par
The student will see a mathematical question rendered from this definition, without its answer.\par
Output only JSON with these fields:\par
- "variables": one to three variables named x, y or z, each mapped to [inclusive\_lower, inclusive\_upper]. Bounds are integers between -100 and 100. The product of the range lengths must not exceed 20000.\par
- "constraints": one to six arithmetic comparisons. Use the variable names, integer constants, +, -, *, \%, //, integer powers **0 through **4, comparisons == != < <= > >=, and optionally and/or. Here \% is the mathematical nonnegative remainder with a positive divisor, and // is floor division. Do not use functions or imports. All expressions must be defined throughout the variable ranges.\par
- "query": \{"kind": "count"\}, or \{"kind": "sum"|"min"|"max", "expression": an integer arithmetic expression\}.\par
The feasible set must be nonempty. Use interacting mathematical constraints rather than a direct statement of the answer. Vary ranges, relations and query type. Do not output a proposed answer, a solution, code, commentary or extra fields.
\end{minipage}}
\caption{Exact instruction prompt given to the math problem synthesizer. All validity bounds are enforced by the fixed interpreter.}
\label{box:prompt}
\end{figure*}

\mypara{Evaluation and Probing Details.}
Each math checkpoint generates 4,560 evaluation trajectories (16/problem on the five competition suites, 4/problem on MATH500; $\text{temp}=0.7, \text{top-}p=0.95$, no top-$k$, non-thinking, 31,744-token cap). The 90 AIME probe items have zero normalized exact match against all 19 inspected training files; 95\% CIs use stratified paired bootstrap (4,000 resamples for mechanistic probes, 10,000 for cross-structure analysis). Code evaluation uses a 16,384-token total context: LiveCodeBench at 4 samples/problem ($\text{temp}=0.7, \text{top-}p=0.8, \text{top-}k=20$); APPS and CodeContests at 1 sample/problem ($\text{temp}=0.2, \text{top-}p=0.95, \text{top-}k=20$); MBPP+ with greedy decoding and lenient grading.

\section{Supplementary Tables and Diagnostics}
\label{sec:supp_tables}
\begin{figure}[!tbp]
\centering\includegraphics[width=0.92\columnwidth]{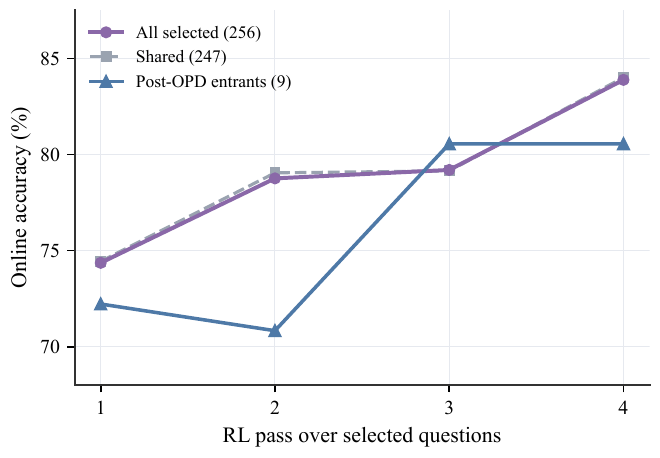}
\caption{Online RL accuracy across four passes over Round-9's 256 selected problems (74.37\% $\to$ 83.89\%), including the 9 post-OPD newly swapped items.}
\label{fig:selection}
\end{figure}

This appendix compiles the full nine-round math/code manifold table (Table~\ref{tab:manifold_full}), sampling budgets, temperature-scaling controls, stage accuracies, Round-9 online RL trajectories (Figure~\ref{fig:selection}, Tables~\ref{tab:sampling}--\ref{tab:rl_online}), nine-round structural statistics and examples (Tables~\ref{tab:structure}--\ref{tab:examples}), full cross-structure breakdown (Table~\ref{tab:structural_transfer}), and reranking/direction diagnostics (Table~\ref{tab:rerank}).

\begin{table*}[!tbp]
\centering\scriptsize
\setlength{\tabcolsep}{1.8pt}
\caption{Complete nine-round statistical manifold and e-geodesic diagnostics on AIME (90 problems, $S_1$ prefix) and CodeContests (100 problems, $S_1$ prefix).}
\label{tab:manifold_full}
\begin{tabular*}{\textwidth}{@{\extracolsep{\fill}}crrrrrrrr@{}}
\toprule
$k$ & AIME Ov16 (pre/post/RL) & AIME RKL (pre/post/RL) & OPD Geo. & RL Resid. & $S_1\!\to\!T_{k+1}$ & Cold Resid. & Code Ov16 (post) & Code RKL\\\midrule
1 & 0.940 / 0.981 / 0.971 & 0.0125 / 0.0010 / 0.0034 & 94.2\% & 99.7\% & 0.01656 & 15.5\% & 0.9569 & 0.01816\\
2 & 0.971 / 0.987 / 0.977 & 0.0034 / 0.0005 / 0.0015 & 86.1\% & 97.4\% & 0.01808 & 27.2\% & 0.9831 & 0.02016\\
3 & 0.977 / 0.988 / 0.982 & 0.0015 / 0.0004 / 0.0011 & 74.3\% & 100.0\% & 0.02328 & 30.1\% & 0.9837 & 0.02468\\
4 & 0.982 / 0.989 / 0.983 & 0.0011 / 0.0003 / 0.0009 & 71.9\% & 86.3\% & 0.02915 & 31.8\% & 0.9849 & 0.02802\\
5 & 0.983 / 0.989 / 0.983 & 0.0009 / 0.0004 / 0.0009 & 64.3\% & 99.3\% & 0.03076 & 30.7\% & 0.9847 & 0.02904\\
6 & 0.983 / 0.989 / 0.980 & 0.0009 / 0.0004 / 0.0013 & 63.8\% & 80.1\% & 0.03453 & 38.2\% & 0.9852 & 0.03140\\
7 & 0.980 / 0.989 / 0.985 & 0.0013 / 0.0004 / 0.0006 & 75.0\% & 98.1\% & 0.03872 & 39.0\% & 0.9844 & 0.03395\\
8 & 0.985 / 0.989 / 0.980 & 0.0006 / 0.0003 / 0.0012 & 53.1\% & 99.1\% & 0.04066 & 45.2\% & 0.9849 & 0.03278\\
\rowcolor{rowtint}9 & 0.980 / 0.989 / 0.984 & 0.0012 / 0.0004 / 0.0009 & 72.3\% & 96.7\% & \textbf{0.04725} & \textbf{45.2\%} & \textbf{0.9846} & \textbf{0.03816}\\\bottomrule
\end{tabular*}

\vspace{11pt}
\footnotesize\setlength{\tabcolsep}{4pt}
\caption{AIME24--26 (90 problems) performance across sampling budgets (\%).}
\label{tab:sampling}
\begin{tabular*}{\textwidth}{@{\extracolsep{\fill}}lrrrrrr@{}}
\toprule Model & avg@16 & pass@2 & pass@4 & pass@8 & pass@16 & vote@16\\\midrule
$S_1$&21.94&28.93&36.32&44.32&52.22&31.85\\
$T_1$&24.31&31.10&38.19&45.47&53.33&32.22\\
$T_{10}$&\textbf{54.79}&\textbf{64.11}&\textbf{69.86}&\textbf{73.02}&\textbf{74.44}&\textbf{66.11}\\\midrule
\rowcolor{rowtint}$T_{10}-T_1$ (pp)&\textbf{+30.49}&\textbf{+33.01}&\textbf{+31.67}&\textbf{+27.56}&\textbf{+21.11}&\textbf{+33.89}\\\bottomrule
\end{tabular*}

\vspace{11pt}
\caption{Forward full-vocabulary KL $\KL(T\Vert S)$ (nats/token) on fixed $S_1$ prefixes, 3-fold global temperature-scaling control, and entropy change.}
\label{tab:kl}\label{tab:temp}
\begin{tabular*}{\textwidth}{@{\extracolsep{\fill}}crrrrrrr@{}}
\toprule Round $k$ & Pre-OPD & Post-OPD & Post-RL & Temp.\ Drop & OPD Drop & Post-Temp.\ Drop & $\Delta$Entropy\\\midrule
1 & 0.015430 & 0.000981 & 0.003609 & 53.52\% & 93.65\% & 86.33\% & $+0.06400$\\
5 & 0.000914 & 0.000351 & 0.000917 & 7.19\% & 61.59\% & 58.61\% & $+0.00774$\\
9 & 0.001120 & 0.000350 & 0.000885 & 18.15\% & 68.79\% & 61.86\% & $-0.01569$\\\bottomrule
\end{tabular*}

\vspace{11pt}
\caption{Stage-wise AIME accuracy (unified avg@4, \%) and 95\% paired bootstrap CIs across representative rounds.}
\label{tab:phase}
\begin{tabular*}{\textwidth}{@{\extracolsep{\fill}}crrrrll@{}}
\toprule $k$ & $S_k$ & $T_k$ & $S_{k+1}$ & $T_{k+1}$ & OPD Gain & RL Gain\\\midrule
1&22.78&23.61&25.00&32.78&$+2.22\;[-1.39,5.83]$&$+7.78\;[3.33,12.78]$\\
5&38.61&43.33&43.06&43.61&$+4.44\;[0.83,8.33]$&$+0.56\;[-3.61,4.72]$\\
9&48.06&48.06&48.33&54.17&$+0.28\;[-4.72,5.28]$&$+5.83\;[0.56,11.11]$\\\bottomrule
\end{tabular*}

\vspace{11pt}
\caption{Round-9 Pool B accuracy evaluation (8 samples/problem) and four-pass online RL trajectory (\%).}
\label{tab:rl_online}
\begin{tabular*}{\textwidth}{@{\extracolsep{\fill}}lrrrrl@{}}
\toprule Subset or Online Stage & Tasks & $S_{10}$ / Pass 1 & $T_9$ / Pass 4 & Adv.\ / $\Delta$ (pp) & 95\% CI\\\midrule
Full Pool B evaluation & 2,048 & 87.29 & 87.22 & $-0.07$ & ---\\
Positive teacher-advantage pool & 455 & 68.79 & 87.58 & +18.79 & ---\\
Final re-selected RL set & 256 & 60.99 & 84.62 & \textbf{+23.63} & ---\\\midrule
Online RL: all selected tasks & 256 & 74.37 & 83.89 & \textbf{+9.52} & $[6.98, 12.11]$\\
Online RL: shared under reranking & 247 & 74.44 & 84.01 & +9.56 & $[6.98, 12.20]$\\
Online RL: newly swapped post-OPD & 9 & 72.22 & 80.56 & +8.33 & $[-2.78, 19.44]$\\\bottomrule
\end{tabular*}
\end{table*}

\begin{table*}[!tbp]
\centering\footnotesize
\caption{Structural evolution of selected synthetic tasks across all nine rounds (format: ``OPD / RL'', 256 tasks per stage).}
\label{tab:structure}
\begin{tabular*}{\textwidth}{@{\extracolsep{\fill}}crrrr@{}}
\toprule Round $k$ & 3-Variable (\%) & Count Query (\%) & Median Domain Size & Median Feasible Set\\\midrule
1 & 46.5 / 29.7 & 69.9 / 70.3 & 6,161 / 2,501 & 66 / 23\\
2 & 92.2 / 79.3 & 99.6 / 79.7 & 1,617 / 1,617 & 43.5 / 28.5\\
3 & 100.0 / 100.0 & 98.4 / 83.2 & 1,617 / 1,617 & 75 / 40\\
4 & 94.9 / 81.2 & 94.9 / 86.3 & 1,617 / 1,617 & 128 / 45.5\\
5 & 100.0 / 100.0 & 98.8 / 88.7 & 4,851 / 1,617 & 318 / 84.5\\
6 & 82.4 / 76.6 & 81.6 / 80.5 & 9,261 / 4,851 & 62 / 34\\
7 & 42.6 / 55.5 & 57.0 / 87.1 & 861 / 1,617 & 29.5 / 23\\
8 & 100.0 / 100.0 & 75.8 / 88.3 & 1,617 / 1,617 & 179.5 / 80\\
9 & 85.9 / 85.5 & 72.7 / 90.2 & 1,617 / 1,617 & 98 / 100.5\\\bottomrule
\end{tabular*}

\vspace{10pt}
\caption{Representative selected synthetic problems from Rounds 1 and 5 (all counting ordered integer solutions).}
\label{tab:examples}
\begin{tabularx}{\textwidth}{>{\raggedright\arraybackslash}p{19mm}>{\raggedright\arraybackslash}p{35mm}Yr}
\toprule Round \& Stage & Integer Variable Ranges & Simultaneous Constraints & Ans.\\\midrule
Round 1 OPD & $x\!\in\![-20,20],y\!\in\![-10,10],z\!\in\![-5,5]$ & $x+y\ge z$; $x-y\le 5$; $2z=x\bmod 5$; $\lfloor y/2\rfloor+z\ge x-10$; $x^2-y\ge 3z$; $y\ne 0$. & 67\\
Round 1 RL & $x\!\in\![-30,30],y\!\in\![-20,20]$ & $x\bmod 5=0$; $y\bmod 3=0$; $x+y\ge 0$; $x-y\le 10$; $\lfloor x/2\rfloor\le\lfloor y/3\rfloor$; $x\ne y$. & 23\\
Round 5 OPD & $x,z\!\in\![-10,10],y\!\in\![-5,5]$ & $x^2+y^2\le z^2+10$; $z-x\ge y+5$; $xy+z\ge 0$; $x+y\le z+5$; $z\bmod 5\ne 0$; $x^2-y^2\le 20$. & 317\\
Round 5 RL & $x\!\in\![-10,10],y\!\in\![-5,5],z\!\in\![-3,3]$ & $x+y\ge z+1$; $xy\le 2z$; $x\bmod 3=1$; $y^2-z\ge 0$; $z+1\le x-y$; $\lfloor(x-y)/2\rfloor\ge z$. & 85\\\bottomrule
\end{tabularx}

\vspace{10pt}
\scriptsize\setlength{\tabcolsep}{2.0pt}
\caption{Accuracy progression ($S_1 \to T_1 \to T_{10}$, \%) stratified by mathematical object class and official MATH500 subjects (10,000 stratified paired bootstrap resamples).}
\label{tab:structural_transfer}
\begin{tabular*}{\textwidth}{@{\extracolsep{\fill}}lrrrrrr@{}}
\toprule
Benchmark Subset & $n$ & $S_1$ & $T_1$ & $T_{10}$ & $T_{10}-T_1$ & 95\% CI\\\midrule
\multicolumn{7}{l}{\textit{AIME24--26 (90 problems, avg@16)}}\\
\quad Integer, divisibility \& finite arith.\ (N) & 12 & 27.08 & 29.69 & 64.06 & +34.38 & $[+19.79, +48.96]$\\
\quad Combinatorics, prob.\ \& discrete (D) & 30 & 13.96 & 16.46 & 46.88 & +30.42 & $[+20.21, +41.04]$\\
\quad Euclidean, analytic \& solid geom.\ (G) & 27 & 22.22 & 23.61 & 58.56 & \textbf{+34.95} & $[+22.69, +47.22]$\\
\quad Real/complex, func., trig \& logs (A) & 13 & 30.29 & 36.54 & 59.62 & +23.08 & $[+11.54, +35.10]$\\
\quad Mixed geom.-disc.\ (M) / word (B) & 6 / 2 & 6.25 / 100.0 & 6.25 / 93.75 & 33.33 / 100.0 & +27.08 / +6.25 & ---\\
\rowcolor{rowtint}\quad \textbf{Non-native core (G+A, 44.4\%)} & \textbf{40} & \textbf{24.84} & \textbf{27.81} & \textbf{58.91} & \textbf{+31.09} & $[+21.56, +40.63]$\\
\quad Remaining items (N+D+M+B, 55.6\%) & 50 & 19.63 & 21.50 & 51.50 & +30.00 & ---\\\midrule
\multicolumn{7}{l}{\textit{All five competition benchmarks (AIME24--26 + AMC23 + BRUMO25, 160 problems, avg@16)}}\\
\rowcolor{rowtint}\quad \textbf{Non-native core (G+A, 44.4\%)} & \textbf{71} & \textbf{38.47} & \textbf{42.08} & \textbf{67.34} & \textbf{+25.26} & $[+18.84, +31.78]$\\
\quad Remaining items (N+D+M+B, 55.6\%) & 89 & 31.39 & 33.57 & 62.79 & +29.21 & ---\\\midrule
\multicolumn{7}{l}{\textit{MATH500 official subjects (All / Level 4--5; avg@4, final column CI corresponds to L4--5)}}\\
\quad Geometry (All / L4--5) & 41 / 23 & 68.90 / 53.26 & 75.00 / 61.96 & 85.98 / 80.43 & +10.98 / \textbf{+18.48} & $[+7.61, +30.43]$\\
\quad Precalculus (All / L4--5) & 56 / 25 & 79.46 / 67.00 & 80.36 / 66.00 & 92.41 / 91.00 & +12.05 / \textbf{+25.00} & $[+10.00, +40.00]$\\
\quad Interm.\ Algebra (All / L4--5) & 97 / 59 & 72.68 / 58.47 & 77.58 / 65.25 & 90.46 / 85.17 & +12.89 / +19.92 & $[+13.14, +27.12]$\\
\quad Counting \& Prob.\ (All / L4--5) & 38 / 25 & 75.66 / 65.00 & 81.58 / 74.00 & 92.11 / 88.00 & +10.53 / +14.00 & $[+7.00, +22.00]$\\
\quad Number Theory (All / L4--5) & 62 / 31 & 92.34 / 89.52 & 95.16 / 92.74 & 99.19 / 98.39 & +4.03 / +5.65 & $[+0.81, +12.10]$\\\bottomrule
\end{tabular*}

\vspace{10pt}
\caption{Round-9 fixed-prefix reranking statistics (left) and OPD vs.\ RL update-direction diagnostics (right).}
\label{tab:rerank}\label{tab:directions}
\begin{tabular*}{\textwidth}{@{\extracolsep{\fill}}lr|cll@{}}
\toprule Reranking Metric & Value & $k$ & Correct--Wrong $\Delta\log p$ & $\cos(d_O, d_R)$\\\midrule
Pure A2D / weighted Spearman & 0.9737 / 0.9890 & 1 & $+0.002564\;[-0.001877,0.006900]$ & $+0.270\;[0.224,0.312]$\\
Pure A2D top-256 shared/swapped & 221 / 35 (13.67\%) & 5 & $+0.000810\;[-0.000422,0.002201]$ & $-0.119\;[-0.152,-0.083]$\\
Final RL shared/swapped/Jaccard & 247 / 9 / \textbf{0.9321} & 9 & $-0.000813\;[-0.002530,0.000933]$ & $-0.213\;[-0.249,-0.177]$\\\bottomrule
\end{tabular*}
\end{table*}


\clearpage
\begin{thebibliography}{99}
\footnotesize\raggedright
\setlength{\itemsep}{1.8pt}
\bibitem{gkd} Rishabh Agarwal et al. 2024. On-Policy Distillation of Language Models: Learning from Self-Generated Mistakes. ICLR. \href{https://arxiv.org/abs/2306.13649}{arXiv:2306.13649}.
\bibitem{odf} Sanghwan Bae, Jiwoo Hong, Min Young Lee, Hanbyul Kim, JeongYeon Nam, and Donghyun Kwak. 2025. Online Difficulty Filtering for Reasoning Oriented Reinforcement Learning. \href{https://arxiv.org/abs/2504.03380}{arXiv:2504.03380}.
\bibitem{sqlm} Lili Chen, Mihir Prabhudesai, Katerina Fragkiadaki, Hao Liu, and Deepak Pathak. 2025. Self-Questioning Language Models. \href{https://arxiv.org/abs/2508.03682}{arXiv:2508.03682}.
\bibitem{sec} Xiaoyin Chen, Jiarui Lu, Minsu Kim, Dinghuai Zhang, Jian Tang, Alexandre Pich\'e, Nicolas Gontier, Yoshua Bengio, and Ehsan Kamalloo. 2025. Self-Evolving Curriculum for LLM Reasoning. \href{https://arxiv.org/abs/2505.14970}{arXiv:2505.14970}.
\bibitem{spin} Zixiang Chen, Yihe Deng, Huizhuo Yuan, Kaixuan Ji, and Quanquan Gu. 2024. Self-Play Fine-Tuning Converts Weak Language Models to Strong Language Models. ICML. \href{https://arxiv.org/abs/2401.01335}{arXiv:2401.01335}.
\bibitem{sftvsrl} Tianzhe Chu, Yuexiang Zhai, Jihan Yang, Shengbang Tong, Saining Xie, Dale Schuurmans, Quoc V. Le, Sergey Levine, and Yi Ma. 2025. SFT Memorizes, RL Generalizes: A Comparative Study of Foundation Model Post-training. ICML. \href{https://arxiv.org/abs/2501.17161}{arXiv:2501.17161}.
\bibitem{deepseekr1} DeepSeek-AI et al. 2025. DeepSeek-R1: Incentivizing Reasoning Capability in LLMs via Reinforcement Learning. \href{https://arxiv.org/abs/2501.12948}{arXiv:2501.12948}.
\bibitem{paired} Michael Dennis, Natasha Jaques, Eugene Vinitsky, Alexandre Bayen, Stuart Russell, Andrew Critch, and Sergey Levine. 2020. Emergent Complexity and Zero-shot Transfer via Unsupervised Environment Design. NeurIPS. \href{https://arxiv.org/abs/2012.02096}{arXiv:2012.02096}.
\bibitem{scalequest} Yuyang Ding et al. 2025. Unleashing LLM Reasoning Capability via Scalable Question Synthesis from Scratch. ACL. \href{https://arxiv.org/abs/2410.18693}{arXiv:2410.18693}.
\bibitem{minillm} Yuxian Gu, Li Dong, Furu Wei, and Minlie Huang. 2024. MiniLLM: Knowledge Distillation of Large Language Models. ICLR. \href{https://arxiv.org/abs/2306.08543}{arXiv:2306.08543}.
\bibitem{rest} Caglar Gulcehre et al. 2023. Reinforced Self-Training (ReST) for Language Modeling. \href{https://arxiv.org/abs/2308.08998}{arXiv:2308.08998}.
\bibitem{mathdata} Dan Hendrycks, Collin Burns, Saurav Kadavath, Akul Arora, Steven Basart, Eric Tang, Dawn Song, and Jacob Steinhardt. 2021. Measuring Mathematical Problem Solving With the MATH Dataset. NeurIPS Datasets and Benchmarks. \href{https://arxiv.org/abs/2103.03874}{arXiv:2103.03874}.
\bibitem{apps} Dan Hendrycks et al. 2021. Measuring Coding Challenge Competence With APPS. NeurIPS Datasets and Benchmarks. \href{https://arxiv.org/abs/2105.09938}{arXiv:2105.09938}.
\bibitem{rzero} Chengsong Huang et al. 2025. R-Zero: Self-Evolving Reasoning LLM from Zero Data. \href{https://arxiv.org/abs/2508.05004}{arXiv:2508.05004}.
\bibitem{livecodebench} Naman Jain, King Han, Alex Gu, Wen-Ding Li, Fanjia Yan, Tianjun Zhang, Sida Wang, Armando Solar-Lezama, Koushik Sen, and Ion Stoica. 2025. LiveCodeBench: Holistic and Contamination Free Evaluation of Large Language Models for Code. ICLR. \href{https://arxiv.org/abs/2403.07974}{arXiv:2403.07974}.
\bibitem{jing2026manifold} Mohan Jing, Yue Yang, Kaili Zhang, Bo Tang, Tao Liu, and Weiqing Li. 2026. Not All Teachers Are Reachable: A Statistical Manifold View of On-Policy Distillation. \href{https://arxiv.org/abs/2612.11322}{arXiv:2612.11322}.
\bibitem{seqkd} Yoon Kim and Alexander M. Rush. 2016. Sequence-Level Knowledge Distillation. EMNLP. \href{https://arxiv.org/abs/1606.07947}{arXiv:1606.07947}.
\bibitem{kimik15} Kimi Team et al. 2025. Kimi k1.5: Scaling Reinforcement Learning with LLMs. \href{https://arxiv.org/abs/2501.12599}{arXiv:2501.12599}.
\bibitem{distillm} Jongwoo Ko, Sungnyun Kim, Tianyi Chen, and Se-Young Yun. 2024. DistiLLM: Towards Streamlined Distillation for Large Language Models. ICML. \href{https://arxiv.org/abs/2402.03898}{arXiv:2402.03898}.
\bibitem{dfopd} Gengsheng Li et al. 2026. Data-Free On-Policy Distillation: How Far Can We Go Without External Data? \href{https://arxiv.org/abs/2609.14193}{arXiv:2609.14193}.
\bibitem{codecontests} Yujia Li et al. 2022. Competition-Level Code Generation with AlphaCode. Science, 378(6624):1092--1097. \href{https://arxiv.org/abs/2203.07814}{arXiv:2203.07814}.
\bibitem{prm800k} Hunter Lightman, Vineet Kosaraju, Yura Burda, et al. 2024. Let's Verify Step by Step. ICLR. \href{https://arxiv.org/abs/2305.20050}{arXiv:2305.20050}.
\bibitem{spiral} Bo Liu, Leon Guertler, Simon Yu, Zichen Liu, Penghui Qi, Daniel Balcells, Mickel Liu, Cheston Tan, Weiyan Shi, Min Lin, Wee Sun Lee, and Natasha Jaques. 2025. SPIRAL: Self-Play on Zero-Sum Games Incentivizes Reasoning via Multi-Agent Multi-Turn Reinforcement Learning. \href{https://arxiv.org/abs/2506.24119}{arXiv:2506.24119}.
\bibitem{evalplus} Jiawei Liu, Chunqiu Steven Xia, Yuyao Wang, and Lingming Zhang. 2023. Is Your Code Generated by ChatGPT Really Correct? Rigorous Evaluation of Large Language Models for Code Generation. NeurIPS. \href{https://arxiv.org/abs/2305.01210}{arXiv:2305.01210}.
\bibitem{prorl} Mingjie Liu, Shizhe Diao, Ximing Lu, Jian Hu, Xin Dong, Yejin Choi, Jan Kautz, and Yi Dong. 2025. ProRL: Prolonged Reinforcement Learning Expands Reasoning Boundaries in Large Language Models. \href{https://arxiv.org/abs/2505.24864}{arXiv:2505.24864}.
\bibitem{drgrpo} Zichen Liu, Changyu Chen, Wenjun Li, Penghui Qi, Tianyu Pang, Chao Du, Wee Sun Lee, and Min Lin. 2025. Understanding R1-Zero-Like Training: A Critical Perspective. \href{https://arxiv.org/abs/2503.20783}{arXiv:2503.20783}.
\bibitem{wizardmath} Haipeng Luo, Qingfeng Sun, Can Xu, Pu Zhao, Jianguang Lou, Chongyang Tao, Xiubo Geng, Qingwei Lin, Shifeng Chen, Yansong Tang, and Dongmei Zhang. 2025. WizardMath: Empowering Mathematical Reasoning for Large Language Models via Reinforced Evol-Instruct. ICLR. \href{https://arxiv.org/abs/2308.09583}{arXiv:2308.09583}.
\bibitem{npo} Chuanyu Qin et al. 2026. Learning from the Near Future: Temporal Self-Distillation for RLVR. \href{https://arxiv.org/abs/2604.20733}{arXiv:2604.20733}.
\bibitem{grpo} Zhihong Shao et al. 2024. DeepSeekMath: Pushing the Limits of Mathematical Reasoning in Open Language Models. \href{https://arxiv.org/abs/2402.03300}{arXiv:2402.03300}.
\bibitem{rlsrazor} Idan Shenfeld, Jyothish Pari, and Pulkit Agrawal. 2025. RL's Razor: Why Online Reinforcement Learning Forgets Less. \href{https://arxiv.org/abs/2509.04259}{arXiv:2509.04259}.
\bibitem{collapse} Ilia Shumailov, Zakhar Shumaylov, Yiren Zhao, Nicolas Papernot, Ross Anderson, and Yarin Gal. 2024. AI models collapse when trained on recursively generated data. Nature, 631(8022):755--759.
\bibitem{restem} Avi Singh, John D. Co-Reyes, Rishabh Agarwal, et al. 2024. Beyond Human Data: Scaling Self-Training for Problem-Solving with Language Models. TMLR. \href{https://arxiv.org/abs/2312.06585}{arXiv:2312.06585}.
\bibitem{a2d} Jiashuo Sun et al. 2026. Ask to Distill: Learning to Synthesize Data for On-Policy Distillation. \href{https://arxiv.org/abs/2610.27450}{arXiv:2610.27450}.
\bibitem{opse} Jiashuo Sun et al. 2026. Zero-Data On-Policy Self-Evolution of Large Language Models. \href{https://arxiv.org/abs/2612.00577}{arXiv:2612.00577}.
\bibitem{dartmath} Yuxuan Tong, Xiwen Zhang, Rui Wang, Ruidong Wu, and Junxian He. 2024. DART-Math: Difficulty-Aware Rejection Tuning for Mathematical Problem-Solving. NeurIPS. \href{https://arxiv.org/abs/2407.13690}{arXiv:2407.13690}.
\bibitem{openmath2} Shubham Toshniwal, Wei Du, Ivan Moshkov, Branislav Kisacanin, Alexan Ayrapetyan, and Igor Gitman. 2025. OpenMathInstruct-2: Accelerating AI for Math with Massive Open-Source Instruction Data. ICLR. \href{https://arxiv.org/abs/2410.01560}{arXiv:2410.01560}.
\bibitem{selfinstruct} Yizhong Wang, Yeganeh Kordi, Swaroop Mishra, Alisa Liu, Noah A. Smith, Daniel Khashabi, and Hannaneh Hajishirzi. 2023. Self-Instruct: Aligning Language Models with Self-Generated Instructions. ACL. \href{https://arxiv.org/abs/2212.10560}{arXiv:2212.10560}.
\bibitem{qwen3} An Yang et al. 2025. Qwen3 Technical Report. \href{https://arxiv.org/abs/2505.09388}{arXiv:2505.09388}.
\bibitem{dce} Shangjian Yin et al. 2026. Recursive Self-Improvement via On-Policy Distillation for Reasoning. \href{https://arxiv.org/abs/2609.30652}{arXiv:2609.30652}.
\newpage
\bibitem{metamath} Longhui Yu, Weisen Jiang, Han Shi, Jincheng Yu, Zhengying Liu, Yu Zhang, James T. Kwok, Zhenguo Li, Adrian Weller, and Weiyang Liu. 2024. MetaMath: Bootstrap Your Own Mathematical Questions for Large Language Models. ICLR. \href{https://arxiv.org/abs/2309.12284}{arXiv:2309.12284}.
\bibitem{dapo} Qiying Yu et al. 2025. DAPO: An Open-Source LLM Reinforcement Learning System at Scale. \href{https://arxiv.org/abs/2503.14476}{arXiv:2503.14476}.
\bibitem{selfreward} Weizhe Yuan, Richard Yuanzhe Pang, Kyunghyun Cho, Sainbayar Sukhbaatar, Jing Xu, and Jason Weston. 2024. Self-Rewarding Language Models. ICML. \href{https://arxiv.org/abs/2401.10020}{arXiv:2401.10020}.
\bibitem{rlboundary} Yang Yue, Zhiqi Chen, Rui Lu, Andrew Zhao, Zhaokai Wang, Shiji Song, and Gao Huang. 2025. Does Reinforcement Learning Really Incentivize Reasoning Capacity in LLMs Beyond the Base Model? \href{https://arxiv.org/abs/2504.13837}{arXiv:2504.13837}.
\bibitem{star} Eric Zelikman, Yuhuai Wu, Jesse Mu, and Noah D. Goodman. 2022. STaR: Bootstrapping Reasoning With Reasoning. NeurIPS. \href{https://arxiv.org/abs/2203.14465}{arXiv:2203.14465}.
\bibitem{simplerl} Weihao Zeng, Yuzhen Huang, Qian Liu, Wei Liu, Keqing He, Zejun Ma, and Junxian He. 2025. SimpleRL-Zoo: Investigating and Taming Zero Reinforcement Learning for Open Base Models in the Wild. \href{https://arxiv.org/abs/2503.18892}{arXiv:2503.18892}.
\bibitem{azr} Andrew Zhao et al. 2025. Absolute Zero: Reinforced Self-play Reasoning with Zero Data. \href{https://arxiv.org/abs/2505.03335}{arXiv:2505.03335}.
\bibitem{promptcot} Xueliang Zhao, Wei Wu, Jian Guan, and Lingpeng Kong. 2025. PromptCoT: Synthesizing Olympiad-level Problems for Mathematical Reasoning in Large Language Models. \href{https://arxiv.org/abs/2503.02324}{arXiv:2503.02324}.
\bibitem{selfchallenging} Yifei Zhou, Sergey Levine, Jason Weston, Xian Li, and Sainbayar Sukhbaatar. 2025. Self-Challenging Language Model Agents. NeurIPS. \href{https://arxiv.org/abs/2506.01716}{arXiv:2506.01716}.
\end{thebibliography}
\end{document}